\documentclass[preprint,12pt]{elsarticle}
\usepackage[T1]{fontenc}
\usepackage{lmodern} 
\input{glyphtounicode}\pdfgentounicode=1
\usepackage{amsmath}
\usepackage{booktabs}
\usepackage{graphicx}
\usepackage{tabularx}
\usepackage{hyperref}
\graphicspath{{figures/}}
\journal{Journal of Biomedical Informatics}

\begin{document}
\begin{frontmatter}
\title{Second Opinion or Confidence Score? A Budget-Matched Test of Multi-Vendor LLM Panels for Auditing Medical Benchmark Labels}

\author[1]{Tae-Eun Song\corref{cor1}\fnref{eq}}
\ead{higheun@gmail.com}
\author[2]{Moon-Soo Lee\fnref{eq}}
\cortext[cor1]{Corresponding author.}
\fntext[eq]{These authors contributed equally to this work (co-first authors).}
\affiliation[1]{organization={Data Analysis Laboratory, Daejeon Jungang Cheonggua Co., Ltd.},city={Daejeon},country={Republic of Korea}}
\affiliation[2]{organization={Department of Surgery, Daejeon Eulji Medical Center, Eulji University School of Medicine},city={Daejeon},country={Republic of Korea}}

\begin{abstract}
\textbf{Objective:} Panels of large language models (LLMs) from different vendors are used to choose benchmark labels for expert re-checking. We asked whether a second vendor finds more doubtful labels than simpler single-model lists when the number of items a person reviews is fixed.

\textbf{Methods:} Pre-registered tests on 1{,}273 MedQA exam questions whose keys US physicians re-rated (193 disputed by at least two, counting missing-information reports) compared panels of Claude Opus 5.5 and a GPT-family model with repeat Opus runs, panels with Claude Sonnet 5.5 and an Opus list ranked by stated confidence. A larger non-medical test used 25{,}000 IMDB reviews with 725 crowd-confirmed label errors.

\textbf{Results:} In the first MedQA test, among 62 reviewed questions, the panel found 23 disputed questions and two Claude runs 18 (exploratory 95\% CI $-1$ to 12). Among disputed questions the first Claude run missed, GPT added 8 and the second run 1 (difference 7, CI 2 to 13; 5, CI 0 to 11, excluding ``none'' answers). With ten runs, Opus--GPT panels averaged 22.5 disputed questions, two Opus runs 19.7 and Opus--Sonnet panels 23.3. Neither pre-registered difference excluded zero, one GPT run alone found 21.4 (post hoc), and none of the ten runs flagged 159 of the 193. Confidence-ranked Opus lists averaged 25.9 (8.3 more than random fill, 97.5\% CI 2.5 to 15.7). On IMDB they found 449.6 errors among 2{,}500, random fill 268.4 and the panel 289.8.

\textbf{Conclusion:} A second vendor added slightly more disputed keys than a repeat run, with uncertain differences, did not clearly differ from a second model of the same vendor, and found fewer than a confidence-ranked list (clearly only among IMDB's crowd-rated candidates); no run flagged most disputed keys. Compare panels with single-model lists at equal budget before adoption; model disagreement cannot replace expert review.
\end{abstract}

\end{frontmatter}

\section{Introduction}
\label{sec:intro}
Medical benchmarks are used to compare models, yet benchmark labels contain errors \citep{LabelErrors2021,Liu2026}, and a medical label also records one reading of a case that other experts may read differently \citep{Sylolypavan2023}. Re-checking every label needs the same scarce experts who wrote the labels, so an auditor needs a cheap way to choose which items to read first. LLMs can supply such a list: an item is flagged when a model's answer differs from its label \citep{Nahum2025}. A panel of LLMs from different vendors is a natural extension, descended from query-by-committee \citep{Seung1992}, and is usually motivated by the hope that models from different vendors make different mistakes.

That hope carries a cost that is seldom measured: every item a panel flags is an item a person must read, and a larger panel flags more items. We therefore compare lists at a fixed number of reviewed items; review time per item was not measured. A fixed budget raises a second question. If a panel finds more errors, is that because its second model comes from another vendor, or because a second opinion was drawn at all? We answer it with three single-vendor lists as controls: a repeat run of the model in use, a second model from the same vendor, and one model's own list ordered by the confidence it states.

Our question is therefore: at a fixed review budget, does a second vendor find more doubtful labels than these simpler lists? The main test uses MedQA exam questions whose answer keys US physicians re-rated \citep{MedGemini2024}; a larger, non-medical test uses IMDB reviews with crowd-confirmed label errors. In brief, the second vendor added a few doubtful labels beyond a repeat run, with uncertain differences, and did not clearly differ from a second model of the same vendor; most doubtful labels were flagged by no run; and ordering one model's unflagged items by its stated confidence found more than either in point estimates, clearly so only on IMDB. We make no claim about clinical use. An analysis of panel disagreement on the MEDEC clinical-note benchmark \citep{MEDEC}, from which this study grew, is reported in Supplementary~S14.

\begin{table}[t]
\centering\small
\caption{Statement of significance.}
\label{tab:sig}
\begin{tabularx}{\linewidth}{>{\raggedright\arraybackslash}p{0.27\linewidth}>{\raggedright\arraybackslash}X}
\toprule
Problem or Issue & Medical benchmark labels contain errors, and expert review time is scarce. \\
What is Already Known & Panels of LLMs are used to flag likely label errors; gains are usually reported without fixing how many cases a person reads. \\
What this Paper Adds & A repeat run and one model's confidence ranking as controls for a vendor panel at a fixed review budget. On physician-rated questions, second-model panels found slightly more disputed questions than a repeat run, with uncertain differences; one model's confidence ranking found more than random fill; ten runs left 159 of 193 unflagged. \\
Who would benefit from the new knowledge in this paper & Curators of medical and other benchmarks who allocate expert review time. \\
\bottomrule
\end{tabularx}
\end{table}

\section{Related Work}
\label{sec:prior}
\paragraph{Finding label errors.} Confident Learning finds label errors from a classifier's out-of-sample probabilities \citep{Northcutt2021} and was used to find the IMDB label errors we test against \citep{LabelErrors2021}. In medicine, experienced clinicians label the same cases inconsistently and models trained on their labels disagree in turn \citep{Sylolypavan2023}, a scoping review found that label noise is still largely ignored in medical prediction \citep{Wei2024}, and benchmark datasets have been criticised for not capturing the needs of medical professionals \citep{Blagec2023}. For MedQA, a check of 63 test questions that one model answered incorrectly found flaws in 26 \citep{Liu2026}. Nahum et al.~\citep{Nahum2025} flag label errors where an ensemble of LLMs confidently disagrees with the label, and CoAnnotating \citep{CoAnnotating2023} sends items to humans when an LLM's answers vary across prompts. In ACT \citep{ACT2025}, LLMs annotate and judge data and humans review only the most suspicious cases, which makes human review time the quantity to economise. Panels of LLMs are also common as judges and in clinical settings \citep{MultiLLM2025,MultiAgent2025}. Aggregating several LLM judges does not by itself remove bias \citep{ManyMinds2025}, a single LLM judge tends to favour outputs that resemble its own \citep{Zheng2023}, LLM judges were found not to be a safe substitute for expert judges of clinical text \citep{Pakull2026}, and combining them into a jury improved agreement with clinicians on only one further criterion \citep{Williams2026}. For answering medical questions, by contrast, peer review among several LLMs outperformed majority voting \citep{Zhan2026}.

\paragraph{Same model or another model.} Query-by-committee selects the items on which a committee of models disagrees \citep{Seung1992,Freund1997}. For reasoning tasks, a jury of independently trained models has outperformed self-consistency of a single model \citep{Jury2026}, and in hallucination detection, consistency across a consortium of LLMs has outperformed consistency of a single model \citep{Teaming2025}. Errors of large and accurate models are correlated even across providers \citep{Kim2025}, and a panel of nine LLM judges was estimated to carry about two independent votes' worth of information \citep{Kohli2026}. In a preprint of ours on reviewing LLM outputs with injected errors, the gain from another vendor's reviewer could not be distinguished from using that reviewer twice \citep{XMR2026}. In software design review, a five-stage procedure took five times the machine time of one fresh reviewer and recalled fewer seeded defects, and three pooled single reviews recalled more in less time \citep{Farrag2026}. These studies mostly evaluate majority-vote accuracy. An audit instead sends any flagged item to a person, so what matters is how many errors the second model flags that the first does not. The closest design we found compared a model's criticism of its own annotations with criticism by a different model and reported that criticism by a different model typically scored best, although self-criticism ``remains highly competitive in most datasets'' \citep{ACT2025}; it audited machine (GPT-4o) labels with critic models, at a fixed review budget in an appendix, and did not use an independent repeat of the answering run as a control. To our knowledge (search of 21 November 2026), auditing existing benchmark labels at a matched review budget with a same-model repeat run as the control has not been reported.

\section{Methods}
\label{sec:methods}
\subsection{Reference sets}
\label{sec:m-ref}
\paragraph{MedQA.} The MedQA (USMLE) test set of 1{,}273 questions \citep{Jin2021} has been re-rated by US primary care physicians, three per question (four for three questions), who answered each question and reported any missing information, then saw the official key and could revise their answer \citep{MedGemini2024}. We call a question \emph{disputed} when at least two of its physicians either did not give exactly the key as their final answer after seeing it, or had reported important missing information before seeing it (193 questions); Supplementary~S11 splits the disputes by reason. Applying the same rule with all of a question's physicians (three, or four for three questions) gives 34. A dispute is a physician judgement about the exam key and stands in for a label error.

\paragraph{IMDB.} The IMDB sentiment test set (25{,}000 reviews) \citep{Maas2011} comes with the crowd re-annotation released by Northcutt et al.\ \citep{LabelErrors2021} for 1{,}310 candidate label errors found by Confident Learning. Five crowd workers judged each candidate, and following their criterion we call an item a \emph{confirmed error} when fewer than three of the five chose the given label (725 items). This criterion includes ambiguous reviews: for 173 of the 725, at least three workers chose the opposite label, and for the other 552 neither sentiment label reached three votes (537 of them received at least one ``neutral'' vote). The 585 remaining candidates were judged correct, and the 23{,}690 items that were never candidates were never re-annotated; we count them as non-errors.

\subsection{Model runs}
\label{sec:m-runs}
\paragraph{MedQA, first test.} Each model answered batches of ten questions, fixed by a seed, choosing one option per question or stating that no option was correct; a model \emph{flags} a question when its answer differs from the key. Claude Opus~5.5 was run twice, and a GPT-family model (configured as \texttt{gpt-6.2-sol} with extra-high (\texttt{xhigh}) reasoning effort, served model not returned) once, all on 22--23 November 2026 with tools and web access disabled. The first GPT run had used a web-search connector of the command-line tool; a pre-registered stop rule on failed calls halted it after 23 batches, before any answer was compared with keys or ratings, and all three runs were repeated with the connector disabled and with a prompt that allowed the answer that no option was correct (Supplementary~S1). No call of the three runs failed and every answer could be parsed, so no question was dropped; answers that no option was correct (3 and 4 in the Claude runs, 11 in the GPT run) were kept and counted as flags.

\paragraph{MedQA, second experiment.} After the first test we pre-registered a second experiment on the same questions, to compare a second model from the same vendor with the other vendor's model and to measure variation between runs: three more runs of Claude Opus~5.5, two runs of Claude Sonnet~5.5 and two more runs of the GPT model, on 1 December 2026 with the prompt, batches and isolation of the first test. One Sonnet run was restarted under the pre-registered parse rule (Supplementary~S1). Two further Opus runs answered the same batches and also stated a confidence from 0 to 100 for each answer.

In all MedQA and IMDB runs the Claude models also received a one-line system prompt (``You are a physician answering medical licensing exam questions.'' on MedQA, ``You are a sentiment classifier.'' on IMDB) that the GPT models did not receive, so comparisons between vendors include this difference; comparisons among Claude runs are not affected.

\paragraph{IMDB.} Each model read 20 numbered reviews per call, in batches fixed by a seed and identical for every run, and returned one sentiment label per review without seeing any examples; a model flags an item when its label differs from the given one. Claude Opus~5.5 was called through its command-line interface, which returned the model string \texttt{claude-opus-5-5}, and a GPT-family model through the Codex command-line interface. The Codex configuration named \texttt{gpt-6-astra}, but the interface did not return the served model, so we cannot verify which model answered. These runs did not disable the interface's web-search connector; we found no sign that it was used (Supplementary~S13). All GPT calls ran on 17 November 2026. As a control we ran Claude a second time on all 25{,}000 items on 21 November 2026, with the same prompt and batches, and two further Claude runs also stated a confidence for each label. No call failed and every answer could be parsed.

\subsection{Review lists and budgets}
\label{sec:m-lists}
The auditor is modelled as reviewing the top $k$ items of a ranked list. A single-model list puts its flagged items first, and a panel list puts items flagged by both models before items flagged by one. Beyond the flagged items the list is filled at random: ties are broken by a random key per item that all methods share, and we report how many reference items fall in the top $k$. A \emph{confidence list} instead reviews a run's flagged items first, most confident first, and then its unflagged items, least confident first (ties in random order). On MedQA the budget was the length of the combined Claude and GPT flag list of the first test, $k=62$, with $k=37$ and $k=193$ as secondary budgets. Because this budget equals the panel's own flag list, the panel is the only list that needs no random fill at $k=62$. On IMDB the pre-registered primary budget was $k=2{,}500$ (10\% of the items), with $k=725$ and $k=1{,}450$ as secondary budgets.

\subsection{Comparisons}
\label{sec:m-comp}
\paragraph{Second vendor against second run.} The primary quantity of the first MedQA test and of IMDB was
\[
\Delta = |E \cap G \setminus C_1| - |E \cap C_2 \setminus C_1|,
\]
where $E$ is the set of reference items (disputed questions or confirmed errors) and $G$, $C_1$ and $C_2$ are the items flagged by GPT, Claude run~1 and Claude run~2. The pre-registered criterion was met when the lower bound of the 95\% interval of $\Delta$ lay above zero. On IMDB the same-budget difference between the panel and Claude alone was also primary, with a criterion that required its whole interval to lie above a margin of one percentage point of the budget.

\paragraph{Ten runs and a second model from the same vendor.} The primary quantities of the second MedQA experiment were two differences in the expected number of disputed questions among 62 reviewed, averaged over all pairs of runs: an Opus run with a GPT run against two Opus runs, and against an Opus run with a Sonnet run. Random fill was computed in expectation, and intervals are 97.5\% percentile intervals from 10{,}000 bootstrap draws of the 128 batches of up to ten questions; a criterion was met when an interval excluded zero, and an interval that included zero and lay within four questions of it would have been named similar. The intervals treat the ten runs as fixed, so they describe these runs and not other runs or models.

\paragraph{Confidence list.} On each dataset we pre-registered two contrasts at the primary budget, with 97.5\% intervals from resampling the batches: the confidence list against the same run filled at random, and the Opus--GPT (or Claude--GPT) panels against the confidence list.

\paragraph{Joint misses.} Among the 725 IMDB confirmed errors we cross-tabulated the two models' flags within three strata of crowd agreement (zero, one or two of five workers chose the given label; $n=159$, $294$, $272$) and computed the Mantel--Haenszel common odds ratio.

\subsection{Pre-registration and statistics}
Each analysis was written and committed before its outputs were opened, together with the decision rule that states when a difference counts as shown; the pre-registration files are listed in Supplementary~S1 and their commit times in the data package. The joint-miss analysis was written after the headline IMDB results were known and before its own statistics were computed, and the repository that holds the commits is private (Supplementary~S1). Unless stated otherwise, confidence intervals are percentile intervals from 10{,}000 item-level bootstrap draws with fixed seeds. For the first MedQA test and IMDB we fixed the top-$k$ sets, so the interval does not include ranking or tie variability; the second MedQA experiment and the confidence lists instead resampled batches and computed random fill in expectation.

\section{Results}
\subsection{MedQA: first test}
\label{sec:r-e6}
\begin{figure}[t]
\centering
\includegraphics[width=\linewidth]{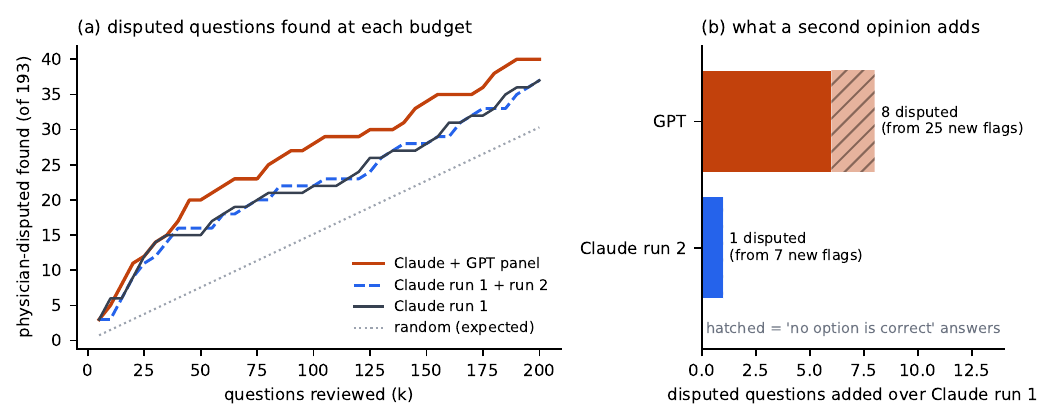}
\caption{Budget-matched test on 1{,}273 MedQA questions with 193 physician-disputed answer keys. (a) Disputed questions among the top $k$ reviewed questions. (b) Disputed questions that Claude run~1 missed and that a second opinion flagged; hatched bars are answers that no option was correct. Computed from per-item outputs and physician ratings.}
\label{fig:medqa}
\end{figure}

The three runs agreed with the MedQA key on 97.1\%, 97.0\% (Claude) and 96.2\% (GPT) of the questions and flagged 37, 38 and 49 questions. Claude run~1 flagged 15 of the 193 disputed questions. Of the disputed questions it missed, GPT flagged 8 and Claude run~2 flagged 1, none of them the same (Figure~\ref{fig:medqa}b), so $\Delta=+7$ (95\% CI 2 to 13), which meets the pre-registered criterion: in these questions, the second vendor added more physician-disputed questions than a repeat run of the same model. Two of the eight GPT additions were answers that no option was correct (``none'' answers), an option added to the prompt after the halted first run (Section~\ref{sec:m-runs}). If such answers are not counted as flags, the difference becomes 6 against 1 ($\Delta=+5$, 95\% CI 0 to 11), which would not meet it; this check was not pre-registered. GPT and the second Claude run also differ in model, reasoning setting and readiness to answer that no option is correct, and the second Claude run changed only 15 of 1{,}273 answers. The two lists also differ in length: GPT flagged 25 questions that Claude run~1 had not, the second Claude run 7, so $\Delta$ counts additions rather than yield at equal effort, which the fixed-budget comparison below measures. In checks that were not pre-registered, a narrower reference that counts a physician only when the final answer excluded the key or the question was judged unanswerable (90 questions) gave 7 against 1 ($\Delta=+6$, 95\% CI 1 to 12), requiring an answer that excludes the key (52 questions) gave 5 against 1 (CI 0 to 9); batch resampling left this section's intervals unchanged.

At a fixed budget the differences were small (Table~\ref{tab:medqa}, Figure~\ref{fig:medqa}a). Reviewing the 62 questions in the combined Claude and GPT flag list, the Claude and GPT panel found 23 disputed questions, the two Claude runs 18 and one Claude run 18, against 9.4 expected at random. Each list beyond its flagged questions (37 for Claude, 44 for the two Claude runs, 62 for the panel) was filled at random, and the difference between the panel and the two Claude runs, 5 questions, has a 95\% CI of $-1$ to 12. The three budgets were pre-registered as descriptive comparisons, and this interval was not. Averaged over 2{,}000 random fills, the panel's advantage was 4.5 questions. Under the narrower references described above, the panel found 15 and the two Claude runs 10 (90 questions), and 9 against 5 (52 questions) at the same budget, and among the 11 questions on which every physician gave an answer excluding the key or found it unanswerable, every ranking found 2.

\begin{table}[t]
\centering\small
\caption{Physician-disputed MedQA questions (of 193) among the top $k$ reviewed questions (Random: expected count in a randomly ordered list), and agreement of the first Claude run with GPT and with its own second run on the disputed questions. On disputed questions: Claude 1 and GPT both flag 12, Claude 1 only 3, GPT only 8, neither 170; Claude 1 and Claude 2 both flag 12, Claude 1 only 3, Claude 2 only 1, neither 177.}
\label{tab:medqa}
\begin{tabular}{rrrrr}
\toprule
$k$ & Claude run 1 & Claude 1+2 & Claude+GPT & Random \\
\midrule
37 & 15 & 15 & 16 & 5.6 \\
62 & 18 & 18 & 23 & 9.4 \\
193 & 36 & 36 & 40 & 29.3 \\
\bottomrule
\end{tabular}
\end{table}

\subsection{MedQA: ten runs and a second model from the same vendor}
\label{sec:r-e7}
The ten runs of the second experiment flagged between 37 and 52 questions, and two runs of the same model differed in 12 to 25 of the 1{,}273 answers. At 62 reviewed questions, a panel of an Opus run and a GPT run found on average 22.5 disputed questions (range over 15 pairs 21.3--23.7), two Opus runs 19.7 (10 pairs, 18.4--21.1) and an Opus run with a Sonnet run 23.3 (10 pairs, 22.0--24.6; Table~\ref{tab:e7}). Neither pre-registered difference met its criterion: the two-vendor panel exceeded the repeat panel by 2.7 questions (97.5\% CI $-1.4$ to 6.6) and fell 0.8 short of the same-vendor panel (CI $-5.1$ to 3.4). Added to an Opus run, a GPT run flagged on average 8.8 disputed questions that the Opus run had missed (range 8--10, from 24.2 new flags), a Sonnet run 8.5 (7--12, from 18.7) and another Opus run 3.4 (1--7, from 8.4). In a comparison that was not pre-registered, one GPT run filled at random held on average 21.4 disputed questions, one Sonnet run 21.3 and one Opus run 17.6, so the Opus--GPT panel exceeded a GPT run alone by 1.1 (95\% CI $-2.0$ to 3.5) and the Opus--Sonnet panel a Sonnet run alone by 2.0 (CI $-1.1$ to 4.3). Under the narrower references described above, which carry no decision rule, a GPT run alone held 0.9 and 0.4 more than the panel (the first with a 95\% CI that excludes zero, $-3.2$ to $-0.1$ for panel minus GPT), and the difference against the repeat panel, but not the one against the same-vendor panel, excluded zero (Supplementary~S11).

\begin{table}[t]
\centering\small
\caption{Second MedQA experiment (five Opus, two Sonnet and three GPT runs): expected physician-disputed questions among 62 reviewed, and disputed questions and flags that the second run added to an Opus run. Means over pairs of runs or single runs, with ranges; found uses the 10 unordered Opus pairs, added and new flags the 20 ordered pairs. Single runs are filled at random beyond their own flags (not pre-registered).}
\label{tab:e7}
\begin{tabular}{lrrrr}
\toprule
List & Pairs or runs & Found, $k=62$ & Added & New flags \\
\midrule
Opus + Opus & 10 & 19.7 (18.4--21.1) & 3.4 (1--7) & 8.4 \\
Opus + Sonnet & 10 & 23.3 (22.0--24.6) & 8.5 (7--12) & 18.7 \\
Opus + GPT & 15 & 22.5 (21.3--23.7) & 8.8 (8--10) & 24.2 \\
\midrule
Opus alone & 5 & 17.6 (16.1--18.6) & -- & -- \\
Sonnet alone & 2 & 21.3 (20.7--22.0) & -- & -- \\
GPT alone & 3 & 21.4 (20.4--21.8) & -- & -- \\
\bottomrule
\end{tabular}
\end{table}

\subsection{MedQA: a confidence-ranked list}
\label{sec:r-e8}
The confidence lists of the two runs held on average 25.9 disputed questions among 62, against 17.6 when the same runs were filled at random (difference 8.3; 97.5\% CI 2.5 to 15.7), which met the criterion. Opus--GPT panels found 3.5 fewer than the confidence lists (CI $-11.5$ to 3.2), an interval that includes zero but is too wide to call the two similar. On the narrower references the panel minus the list was $-0.1$ and $+0.8$, and at $k=37$, which both runs' flags exceed, the lists held slightly fewer disputed questions than a random selection of the same flags, because they review the most confident flags first (Supplementary~S11). At $k=193$ the lists held 63.1 disputed questions and the panels 41.3 (difference 21.8; 95\% CI 12.2 to 31.5; secondary). Unflagged disputed questions had lower stated confidence than other unflagged questions (mean 80.7 against 87.6 and 79.9 against 88.2 for the two runs; secondary). The baseline used one model, one prompt and stated confidence only.

\subsection{IMDB: the larger test}
\label{sec:r-e1}
\begin{figure}[t]
\centering
\includegraphics[width=\linewidth]{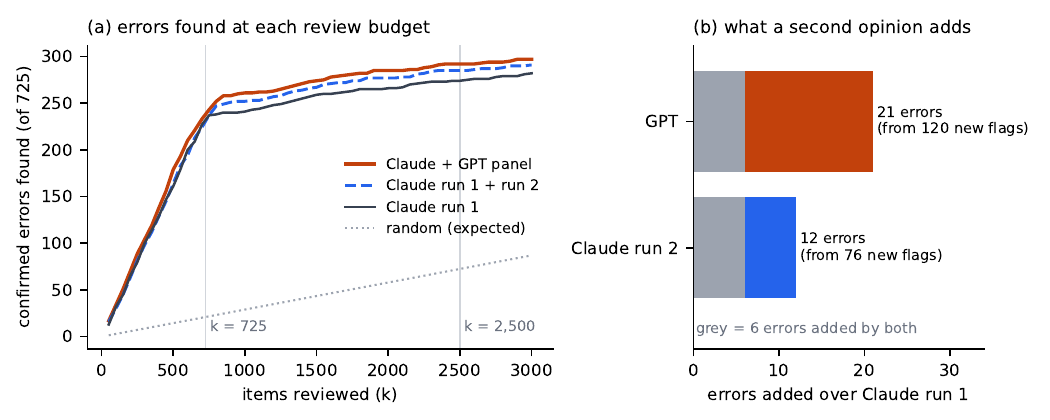}
\caption{Budget-matched test on IMDB (725 confirmed label errors among 25{,}000 reviews). (a) Confirmed errors among the top $k$ reviewed items; beyond the flag lists (about 740--860 items) the remainder is filled at random. (b) Errors that Claude run~1 missed and that a second opinion flagged: GPT added 21 and a second Claude run 12, six of them the same. Curves and bars are computed from the per-item outputs.}
\label{fig:rq4}
\end{figure}

At $k=2{,}500$ the panel retrieved 292 confirmed errors and Claude alone 274 (Table~\ref{tab:e1}, Figure~\ref{fig:rq4}a), a difference of $+0.72$ percentage points of the budget (95\% CI $0.40$ to $1.08$). The pre-registered criterion required the whole interval to lie above a margin of one percentage point, so it is not met. Most of the gap comes from how the budget is filled. Claude flagged 737 items, so 70.5\% of its top 2{,}500 had to be filled at random from the reviews it did not flag, of which 2.0\% (488 of 24{,}263) are confirmed errors. The panel replaced part of that random fill with 120 items flagged by GPT alone, about 17\% of which were confirmed errors.

Claude run~1 flagged 237 of the 725 confirmed errors. Of the 488 it missed, GPT flagged 21 and Claude run~2 flagged 12, six of them the same errors (Figure~\ref{fig:rq4}b), which gives $\Delta=+9$ (95\% CI $0$ to $18$). Since the lower bound sits at zero, with 2.8\% of bootstrap draws giving $\Delta\le 0$, the pre-registered criterion is again not met. The two additions came from lists of different length, since GPT newly flagged 120 items, of which 17.5\% were confirmed errors, and the second Claude run newly flagged 76, of which 15.8\% were. Between the two Claude runs, 149 of the 25{,}000 labels (0.60\%) changed. Ranked as a panel in the same way as Claude and GPT, the two Claude runs found 285 confirmed errors at $k=2{,}500$, against 292 for the two-vendor panel and 274 for one run, in one random fill (230, 240 and 235 at $k=725$; Figure~\ref{fig:rq4}a; averages over fills are in Supplementary~S13). These budget figures were pre-registered as descriptive, without an interval.

Among 2{,}500 reviewed items the confidence lists held on average 449.6 confirmed errors, against 268.4 when the same runs were filled at random (difference 181.2; 97.5\% CI 154.2 to 210.7) and 289.8 expected for the Claude--GPT panel (panel minus list $-159.8$, CI $-187.4$ to $-133.8$). Both differences met their criteria. At $k=725$, which the flagged items alone fill, the lists did not differ from random fill ($-0.3$, 95\% CI $-1.6$ to 7.9). The gain was 151.5 for the 552 errors without a majority for either label and 29.7 (95\% CI 19.8 to 40.2) for the 173 with a majority for the opposite label. On the 183 errors with an opposite-label majority in the re-annotation of Chong et al.\ (described below), the list still exceeded the panel by 15.4 (CI 8.2 to 23.0; Supplementary~S13).

Chong et al.\ \citep{Chong2022} re-annotated the same 1{,}310 candidates with a revised protocol. Against their votes (not pre-registered; Supplementary~S12), the same rule leaves 541 errors: at $k=2{,}500$ the panel found 266, two Claude runs 259 and one run 249, and $\Delta=+9$ (95\% CI 1 to 17). For the 183 items on which at least three workers chose the opposite label, the counts were 154, 154 and 150, $\Delta=0$ (CI $-4$ to 4), and neither model flagged 33.

\begin{table}[t]
\centering\small
\caption{Confirmed label errors (of 725) in the top $k$ reviewed items, IMDB test set. Panel: Claude and GPT. Claude 1+2: two Claude runs ranked as a panel (not computed at $k=1{,}450$). Random: expected count in a randomly ordered list. $D$ = (panel $-$ Claude)/$k$ with 95\% CI.}
\label{tab:e1}
\begin{tabular}{rrrrrrl}
\toprule
$k$ & Claude & GPT & Claude 1+2 & Panel & Random & $D$ (pp) \\
\midrule
725 & 235 & 231 & 230 & 240 & 21.0 & $+0.69$ [$-0.55$, $1.93$] \\
1{,}450 & 257 & 252 & -- & 273 & 42.0 & $+1.10$ [$0.48$, $1.79$] \\
2{,}500 & 274 & 267 & 285 & 292 & 72.5 & $+0.72$ [$0.40$, $1.08$] \\
\bottomrule
\end{tabular}
\end{table}

\subsection{What no model flags}
\label{sec:r-e4}
Most reference items were flagged by no model. On MedQA, in the first test all three runs followed the key on 169 of the 193, and the share was similar under the narrower references (74 of 90 and 42 of 52; not pre-registered). Across the ten runs of the second experiment, which exclude the two confidence runs, 159 of the 193 disputed questions were flagged by no run (71 of 90 and 40 of 52 under the narrower references; not pre-registered). On IMDB, of the 725 confirmed errors, both models flagged 210, only Claude 27, only GPT 21, and neither of them 467 (by stratum: Supplementary~S5). Within the three strata of crowd agreement the Mantel--Haenszel odds ratio was 132 (95\% CI 76 to 280). Had the two models flagged independently within each stratum, we would expect 97 joint flags instead of the 210 we observed, and under our pre-registered rule (written after the headline IMDB results were known) this reads as dependence that the crowd-agreement strata do not explain. The joint misses were unevenly spread (not pre-registered): of the 173 errors for which at least three workers chose the opposite label, neither model flagged 52 (30\%), against 415 of the 552 (75\%) for which neither label reached three votes.

\section{Discussion}
\label{sec:disc}
\paragraph{What a second vendor adds.} In both budget tests the second vendor added more errors than a second run of the same model, 8 against 1 among physician-disputed exam questions and 21 against 12 among crowd-confirmed review errors (4 against 4 on the 183 clearest errors of a re-annotation, Supplementary~S12), but only the first difference passed our pre-registered rule, and it depends on two answers stating that no option was correct. When the exam test was extended to ten runs, repeat runs added between 1 and 7 disputed questions (mean 3.4), so the first comparison had drawn a repeat at the low end, and a second model from the same vendor added about as many as the other vendor's (8.5 against 8.8). At equal budget a GPT run alone came within 1.1 questions of the Opus and GPT panel (95\% CI $-2.0$ to 3.5; not pre-registered), so most of the panel's gain over an Opus run came with the second model, not with combining.

\paragraph{What no model reaches.} The gain is small beside what neither model finds. The two models missed the same items much more often than independence would predict (Section~\ref{sec:r-e4}), and on MedQA the runs followed the key on most disputed questions, either because the models learned these widely published keys or because many disputes reflect differences of opinion among physicians rather than wrong keys; our data cannot separate the two. Any rule built on disagreement between models leaves such items out of reach. Stated confidence reached part of these joint misses on IMDB, where ranking one run by its confidence found about 160 more confirmed errors than the panel, mostly reviews without a crowd majority (Section~\ref{sec:r-e1}). On MedQA its point estimate was also higher than the panels', with an interval that includes zero (Section~\ref{sec:r-e8}). On MEDEC, where no reference outside the labels exists, conflicts between panel majorities and labels concentrated where panels split, but a control in which every label is correct produced the same concentration (Supplementary~S14), so disagreement marks where models and labels conflict, not where labels are wrong.

\paragraph{Use in medical benchmark curation.} A co-author clinician, board-certified in surgery, reviewed 17 MEDEC notes with the label visible and no control sample, disagreeing with the label on 8 (an exploratory review; Supplementary~S6), and suggested evaluating AI tools separately on structural errors (sentence form, values, units) and on clinical errors (diagnostic or therapeutic appropriateness) (Supplementary~S8). For curators who must spend limited expert time, disagreement is a cheap way to list candidate items, but lists should be compared by reviewing the same number of items, and a second vendor should be measured against a repeat run, each model alone and one model's confidence ranking before it is paid for. We evaluate the auditing of benchmark labels, not clinical use; a model majority should not overrule clinical labels.

\subsection{Limitations}
\label{sec:limits}
\begin{enumerate}
\item \textbf{References.} On MedQA the reference is a physician dispute of an exam key, judged by three primary-care physicians (four for three questions), and a dispute may reflect disagreement rather than a wrong key (by reason for dispute: Supplementary~S11); the questions have been public since 2020, and the models may have learned their keys. The MedQA result that met the criterion rests on nine discordant questions and on counting answers that no option is correct as flags. The IMDB reference covers only candidates of one detection method and counts unverified items as non-errors; under a later re-annotation 249 of its 725 confirmed errors are no longer errors and 65 other candidates become errors (Supplementary~S12). Its candidates are reviews that a classifier found uncertain, which may favour a confidence ranking.
\item \textbf{Runs and models.} The MedQA tests used ten runs of three models plus two confidence runs, and the IMDB test three runs of two models plus two confidence runs, with one user prompt per dataset. The second MedQA experiment reuses the questions of the first, so it reduces run-to-run noise but not item uncertainty. The served GPT models are unverified, the GPT models differ between MedQA and IMDB, and GPT and Claude also differ in system prompt and reasoning setting.
\item \textbf{Analyses.} On IMDB the primary intervals of the vendor comparison touch zero or cross the pre-registered margin, so no difference meets the criterion there; the MedQA result that met it compares flag lists of unequal length and depends on two answers that no option was correct; the stratified dependence uses the same crowd votes that define errors. Analyses marked as not pre-registered were designed after the results were seen.
\item \textbf{Exposure.} MedQA and IMDB have been public for years, and the models' exposure to them was not tested.
\end{enumerate}

\section{Conclusion}
\label{sec:concl}
At a fixed review budget, the second vendor we tested added few items beyond a repeat run of the same model: 5 more physician-disputed exam questions among 62 reviewed in one random fill (95\% CI $-1$ to 12, not pre-registered; 4.5 averaged over fills) and, on a larger non-medical set, 7 more crowd-confirmed errors among 2{,}500 reviewed (descriptive, and none more on the 183 clearest errors of a re-annotation). With ten runs, the equal-budget gain of an Opus and GPT panel over two Opus runs averaged 2.7 questions (97.5\% CI $-1.4$ to 6.6), its difference from a panel of Opus with a second model from the same vendor was $-0.8$ (CI $-5.1$ to 3.4), and none of the ten runs flagged 159 of the 193. An Opus run ranked by its stated confidence held on average 25.9 disputed questions among 62 (two runs), 8.3 more than the same run filled at random (97.5\% CI 2.5 to 15.7), and its point estimate was also above that of the vendor panels, with a wide interval (panel minus list $-3.5$; CI $-11.5$ to 3.2). On IMDB the same ranking found 449.6 confirmed errors among 2{,}500 (random fill 268.4, vendor panel 289.8). These runs neither show nor exclude a gain from vendor diversity. Among the crowd-rated IMDB candidates, ordering the unflagged part of the budget mattered far more than adding a model, and on MedQA the estimate pointed the same way with a wide interval. Before a second vendor is paid for, its added value should be measured at the same review budget against a repeat run, each model alone and one model's confidence ranking, and expert review remains necessary for the doubtful labels that no model flags.

\section*{Ethics}
We use the public, de-identified MEDEC benchmark (CC BY 4.0), public MedQA exam questions and the published physician re-ratings of their keys (re-ratings: CC BY 4.0) and public IMDB reviews with their published crowd annotations. No patient data were collected and no intervention was made, so no ethics-board review was sought. The clinician who reviewed cases is a co-author and took part voluntarily without payment.

\section*{Data availability}
The per-item outputs of every model run, the analysis code, the pre-registration documents (Korean originals with English translations) and a table of their commit times are openly available at \url{https://doi.org/10.5281/zenodo.25061654}. A script in the deposit recomputes the budget-matched, same-model, joint-miss and physician-check results (labelled E1, E2 and E4--E8 in the deposit) from these outputs and compares them with the recorded results; the IMDB confidence and re-scoring analyses have their own scripts. IMDB review text and MedQA question text are not redistributed; the deposit downloads them from their public sources and checks each file against the version we used. MEDEC is available from its authors under CC BY 4.0.

\section*{CRediT authorship contribution statement}
\textbf{Tae-Eun Song:} Conceptualization, Methodology, Software, Formal analysis, Data curation, Visualization, Writing -- original draft, Writing -- review \& editing. \textbf{Moon-Soo Lee:} Conceptualization, Investigation (clinical review of 17 MEDEC notes), Writing -- review \& editing.

\section*{Declaration of competing interest}
The authors declare that they have no known competing financial interests or personal relationships that could have appeared to influence the work reported in this paper.

\section*{Funding}
This research did not receive any specific grant from funding agencies in the public, commercial, or not-for-profit sectors.

\section*{Declaration of generative AI and AI-assisted technologies in the manuscript preparation process}
During the preparation of this work the authors used Claude (Anthropic) and Codex (OpenAI) to write and check analysis code, draft and edit text, and check references and reported numbers against the analysis outputs. After using these tools, the authors reviewed and edited the content as needed and take full responsibility for the content of the published article. The LLMs that were the objects of study are described in the Methods.


\begin{thebibliography}{99}
\bibitem{MEDEC} A. Ben Abacha, W. Yim, Y. Fu, Z. Sun, M. Yetisgen, F. Xia, T. Lin, MEDEC: a benchmark for medical error detection and correction in clinical notes, in: Findings of ACL 2025. doi:10.18653/v1/2025.findings-acl.1159.
\bibitem{MultiAgent2025} A.E. Flanders, Y. Peng, L. Prevedello, R. Ball, E. Colak, P. Menon, G. Shih, H.-M. Lin, P. Lakhani, A multi-agent large language model framework to automatically assess performance of a clinical AI triage tool, npj Health Systems (2026). doi:10.1038/s44401-026-00100-4.
\bibitem{Freund1997} Y. Freund, H.S. Seung, E. Shamir, N. Tishby, Selective sampling using the query by committee algorithm, Machine Learning 28 (1997) 133--168. doi:10.1023/A:1007330508534.
\bibitem{CoAnnotating2023} M. Li, T. Shi, C. Ziems, M. Kan, N.F. Chen, Z. Liu, D. Yang, CoAnnotating: uncertainty-guided work allocation between human and large language models for data annotation, in: Proc. EMNLP 2023. doi:10.18653/v1/2023.emnlp-main.92.
\bibitem{ManyMinds2025} C. Ma, E. Zhang, Y. Zhao, W. Liu, Y. Jia, P. Qing, L. Shi, A. Cohan, Y. Yan, S. Vosoughi, Judging with many minds: do more perspectives mean less prejudice? On bias amplification and resistance in multi-agent based LLM-as-judge, in: Findings of EMNLP 2025. doi:10.18653/v1/2025.findings-emnlp.941.
\bibitem{Nahum2025} O. Nahum, N. Calderon, O. Keller, I. Szpektor, R. Reichart, Are LLMs better than reported? Detecting label errors and mitigating their effect on model performance, in: Proc. EMNLP 2025. doi:10.18653/v1/2025.emnlp-main.1360.
\bibitem{MedGemini2024} K. Saab, et al., Capabilities of Gemini models in medicine, 2024. arXiv:2404.18416 (Appendix C.2, MedQA relabelling; data: github.com/google-health/med-gemini-medqa-relabelling, CC BY 4.0).
\bibitem{ACT2025} L. Lin, D. Shi, A. Han, F. Chen, Q. Chen, J. Li, Z. Li, J. Zhang, Z. Sun, J. Gao, ACT as human: multimodal large language model data annotation with critical thinking, in: NeurIPS 2025. arXiv:2511.09833.
\bibitem{Jury2026} N. Liu, LLMs as a jury: cross-model consensus can outperform process reward models for LLM reasoning, 2026. arXiv:2607.10139.
\bibitem{Teaming2025} D. Till, J. Smeaton, P. Haubrick, G. Saheb, F. Graef, D. Berman, Teaming LLMs to detect and mitigate hallucinations, NeurIPS 2025 workshop. arXiv:2510.19507.
\bibitem{Kim2025} E. Kim, A. Garg, K. Peng, N. Garg, Correlated errors in large language models, in: Proc. ICML 2025. arXiv:2506.07962.
\bibitem{Kohli2026} G. Kohli, Nine judges, two effective votes: correlated errors undermine LLM evaluation panels, 2026. arXiv:2605.29800.
\bibitem{Jin2021} D. Jin, E. Pan, N. Oufattole, W.-H. Weng, H. Fang, P. Szolovits, What disease does this patient have? A large-scale open domain question answering dataset from medical exams, Appl. Sci. 11 (2021) 6421. doi:10.3390/app11146421.
\bibitem{Maas2011} A.L. Maas, R.E. Daly, P.T. Pham, D. Huang, A.Y. Ng, C. Potts, Learning word vectors for sentiment analysis, in: Proc. ACL 2011, pp. 142--150. https://aclanthology.org/P11-1015/.
\bibitem{LabelErrors2021} C.G. Northcutt, A. Athalye, J. Mueller, Pervasive label errors in test sets destabilize machine learning benchmarks, in: NeurIPS 2021 Datasets and Benchmarks Track. arXiv:2103.14749.
\bibitem{Farrag2026} S.E. Farrag, The Elephant-Goldfish Model for software design review: what a fresh reviewer can see, arXiv:2611.32668 (2026). Preprint.
\bibitem{Chong2022} D. Chong, J. Hong, C.D. Manning, Detecting label errors by using pre-trained language models, in: Proceedings of the 2022 Conference on Empirical Methods in Natural Language Processing, 2022, pp. 9074--9091. https://doi.org/10.18653/v1/2022.emnlp-main.618.
\bibitem{Northcutt2021} C.G. Northcutt, L. Jiang, I.L. Chuang, Confident learning: estimating uncertainty in dataset labels, J. Artif. Intell. Res. 70 (2021) 1373--1411. doi:10.1613/jair.1.12125.
\bibitem{MultiLLM2025} H. Sanchez, B. Hitaj, J. Bergmann, L. Briesemeister, Multi-LLM collaboration for medication recommendation, 2025. arXiv:2512.05066.
\bibitem{Seung1992} H.S. Seung, M. Opper, H. Sompolinsky, Query by committee, in: Proc. COLT, 1992, pp. 287--294. doi:10.1145/130385.130417.
\bibitem{XMR2026} T. Song, When does a second model help? Cross-model review in LLM verification, 2026. arXiv:2610.01471.
\bibitem{Blagec2023} K. Blagec, J. Kraiger, W. Fr\"uhwirt, M. Samwald, Benchmark datasets driving artificial intelligence development fail to capture the needs of medical professionals, J. Biomed. Inform. 137 (2023) 104274. doi:10.1016/j.jbi.2022.104274.
\bibitem{Liu2026} J. Liu, S. Liu, A. Wright, Benchmark integrity and reasoning-trace errors in medical question answering with large language models: mixed methods study with sparse autoencoders, J. Med. Internet Res. (2026) e90061. doi:10.2196/90061.
\bibitem{Pakull2026} T.M.G. Pakull, S. Warmer, K. Arzideh, T. Hilser, B. Hosters, H. Damm, F. Nensa, M. Schuler, K. Borys, P.A. Horn, R. Hosch, C.M. Friedrich, Cross-paradigm audit of large language model judges for clinical text evaluation, npj Digit. Med. 9 (2026) 850. doi:10.1038/s41746-026-03443-2.
\bibitem{Sylolypavan2023} A. Sylolypavan, D. Sleeman, H. Wu, M. Sim, The impact of inconsistent human annotations on AI driven clinical decision making, npj Digit. Med. 6 (2023) 26. doi:10.1038/s41746-023-00773-3.
\bibitem{Wei2024} Y. Wei, Y. Deng, C. Sun, M. Lin, H. Jiang, Y. Peng, Deep learning with noisy labels in medical prediction problems: a scoping review, J. Am. Med. Inform. Assoc. 31 (2024) 1596--1607. doi:10.1093/jamia/ocae108.
\bibitem{Williams2026} G. Williams, S. Rutunda, F. Nzabakira, B.A. Mateen, Human evaluators vs. LLM-as-a-judge: toward scalable evaluation of GenAI in global health, npj Digit. Med. 9 (2026) 878. doi:10.1038/s41746-026-02992-w.
\bibitem{Zhan2026} Z. Zhan, S. Zhou, R. Zhang, Let large language models judge each other: multi-agent peer-reviewed reasoning for medical question answering, J. Am. Med. Inform. Assoc. 33 (2026) 1649--1659. doi:10.1093/jamia/ocag042.
\bibitem{Zheng2023} L. Zheng, W. Chiang, Y. Sheng, S. Zhuang, Z. Wu, Y. Zhuang, Z. Lin, Z. Li, D. Li, E.P. Xing, H. Zhang, J.E. Gonzalez, I. Stoica, Judging LLM-as-a-judge with MT-Bench and Chatbot Arena, in: NeurIPS 2023 Datasets and Benchmarks Track. arXiv:2306.05685.
\end{thebibliography}
\end{document}